\documentclass[letterpaper]{article}
\PassOptionsToPackage{table}{xcolor}
\usepackage{aaai2027}
\usepackage[hyphens]{url}
\usepackage{graphicx}
\usepackage{natbib}
\usepackage{caption}
\usepackage{microtype}
\usepackage{algorithm}
\usepackage{algpseudocode}
\usepackage{amsmath,amssymb,amsfonts}
\usepackage{amsthm}
\usepackage{mathtools}
\usepackage{booktabs}
\usepackage{multirow}
\usepackage{array}
\usepackage{xcolor}
\usepackage{pifont}
\usepackage{bm}
\usepackage{tikz}
\usetikzlibrary{arrows.meta,positioning,shapes.geometric,calc,fit,backgrounds,shadows.blur}

\definecolor{uglblue}{HTML}{155F9E}
\definecolor{uglteal}{HTML}{0E8A6E}
\definecolor{uglorange}{HTML}{E18727}
\definecolor{uglred}{HTML}{C0392B}
\definecolor{uglgray}{HTML}{8C8C8C}
\definecolor{ugllight}{HTML}{EAF1F8}
\definecolor{tabrowbg}{HTML}{F5F8FB}
\definecolor{tabrowhl}{HTML}{D9E8F6}
\definecolor{uglpurple}{HTML}{7E6BB5}
\tikzset{
  blk/.style={draw=uglgray!90, fill=white, rounded corners=2pt, align=center,
              font=\scriptsize, inner sep=3pt, minimum height=5.5mm},
  frozen/.style={blk, fill=black!6, draw=black!45},
  train/.style={blk, fill=ugllight, draw=uglblue, thick},
  loss/.style={blk, fill=white, draw=uglteal, minimum width=21mm},
  arr/.style={-{Stealth[length=1.6mm]}, line width=0.55pt, draw=black!60},
  garr/.style={-{Stealth[length=1.7mm]}, line width=0.8pt, draw=uglblue, dashed},
  warr/.style={-{Stealth[length=1.6mm]}, line width=0.55pt, draw=uglteal},
  lbl/.style={font=\scriptsize, text=black!60},
}
\newcommand{\cmark}{\ding{51}}

\theoremstyle{plain}

\theoremstyle{definition}
\newtheorem{definition}{Definition}

\newcommand{\Ntr}{N_{\mathrm{tr}}}
\newcommand{\Nte}{N_{\mathrm{te}}}
\newcommand{\UGL}{\textsc{FGR}}

\title{Beyond Binary Selection: Fuzzy Granular Routing\\for Audio-Visual Test-Time Adaptation}
\author{Yuanpeng He\textsuperscript{1,2}, Lijian Li\textsuperscript{3,*},
Chung-ju Huang\textsuperscript{1,2}, Wenpin Jiao\textsuperscript{1,2,*}}
\affiliations{
\textsuperscript{1}Key Laboratory of High Confidence Software Technologies (Peking University), Ministry of Education\\
\textsuperscript{2}School of Computer Science, Peking University, Beijing 100871, China\\
\textsuperscript{3}Department of Computer and Information Science, University of Macau, Macau, China\\
heyuanpeng@stu.pku.edu.cn\\
\textsuperscript{*}Corresponding authors
}

\begin{document}
\maketitle

\begin{abstract}
In audio-visual test-time adaptation, a model can assign high confidence to a prediction driven by a corrupted modality.
Minimizing entropy can reinforce that error, while discarding every uncertain prediction wastes information about the distribution of classes in a batch.
We propose Fuzzy Granular Routing (\UGL), a source-free method that uses agreement between weakly and strongly augmented views to decide how each unlabeled example contributes to adaptation.
Reliable examples guide evidential alignment, moderately reliable ones receive gentle entropy sharpening, and uncertain ones encourage diversity across the batch.
An inverse-risk controller balances these objectives online, while a trust floor restores the source parameters and suspends further updates when reliable examples remain scarce.
\UGL{} adapts only the query, key, and value projections of the first fusion block, about $1.1\%$ of the backbone, and leaves the inference graph unchanged.
On Kinetics50-C and VGGSound-C, \UGL{} outperforms READ across all 15 video corruptions on each benchmark.
When both modalities degrade together on Kinetics50-C, \UGL{} raises mean accuracy from $11.8\%$ to $20.3\%$ across twelve combinations of video noise and recorded environmental sounds.
\end{abstract}

\section{Introduction}

\label{sec:intro}
Multi-modal foundation models~\cite{zhou2022audio,
zverev2025vggsounder, shu2025audio, gong2023contrastive} are the de facto
backbone of multimedia understanding, yet deploying them in open, dynamic
environments is routinely obstructed by severe distribution
shifts~\cite{hendrycks2019benchmarking, qiu2022benchmarking}. Unlike the uni-modal case, real-world multi-modal data
suffer from \emph{heterogeneous modality corruption}~\cite{DBLP:conf/cvpr/ShinTZSLGKY22}:
a camera may degrade under motion blur or poor illumination while the microphone
stays pristine, or a microphone may be swamped by traffic or wind noise while the
camera is clear. This asymmetry of reliability introduces a critical
vulnerability. During inference, models exhibit \emph{reliability
bias}~\cite{DBLP:conf/iclr/Yang0Z0024, zhao2025attention}: they inadvertently
over-rely on the corrupted modality because their entrenched pre-training priors
still treat it as informative, which precipitates significant performance
degradation.

\begin{figure}[t]
  \centering
  \includegraphics[width=\columnwidth]{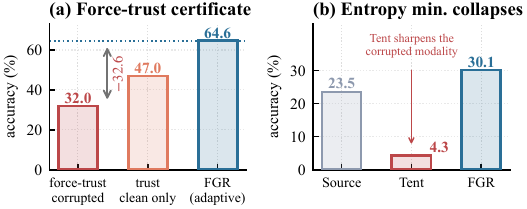}
  \caption{Both streams contribute under video corruption.
  (a)~On Kinetics50-C snow, accuracy with only the corrupted video
  ($31.98\%$) or only the clean audio ($46.98\%$) falls well below
  \UGL's adaptive fusion accuracy ($64.60\%$). (b)~Entropy minimization (Tent) collapses to $4.3\%$ on
  audio-corrupted VGGSound-C; \UGL{} sustains $30.1\%$.}
  \label{fig:cert}
\end{figure}

\noindent\textbf{Reliability bias can impair adaptation.}
In a controlled experiment on Kinetics50-C snow (Fig.~\ref{fig:cert}), zeroing
the clean audio and relying on the corrupted video lowers accuracy by
$32.6$ points relative to \UGL's adaptive weighting. Naive entropy
minimization (Tent) degenerates to $4.3\%$ on audio-corrupted VGGSound-C by
sharpening predictions that the corrupted stream dominates. Audio-visual
TTA must therefore counteract reliability bias even when confidence is high.

\noindent\textbf{Existing adaptation is too coarse.} Test-Time Adaptation
(TTA)~\cite{wang2021tent,DBLP:conf/icml/NiuW0CZZT22,DBLP:conf/iclr/Niu00WCZT23,wang2022continual}
minimizes prediction entropy or performs confidence-gated self-training, born
in the uni-modal setting; applied monolithically, the optimizer is dominated by
overconfident-but-corrupted modalities. Recent multi-modal
TTA~\cite{DBLP:conf/iclr/Yang0Z0024,zhao2025attention,lei2024two} therefore
\emph{selects}, suppressing unreliable modalities by attention reweighting. Yet
\emph{hard thresholds and binary selection are too coarse} for a continuum of
reliability: they waste informative medium-confidence samples that often pin down
decision boundaries, and over-sharpening uncertain samples in high-noise regimes
degenerates the predictive distribution.

\noindent\textbf{Our approach.}
We propose \emph{Fuzzy Granular Routing} (\UGL), which replaces hard
selection with a \emph{fuzzy soft partition} of the test stream into
\emph{high}/\emph{medium}/\emph{uncertain} granules (from weak--strong augmentation
consensus). Crucially, membership selects \emph{the type of objective}, not a mere
scalar weight: the high granule gets hyper-evidential alignment with a triplet
focal risk, the medium ``gray area'' gentle entropy sharpening, and the uncertain
granule batch-diversity regularization. A \emph{hyperparameter-free} inverse-risk
trust controller fuses them online, equipped with a \emph{trust floor} that
restores the source anchor and suspends adaptation when the high-trust
granule repeatedly starves. Adaptation tunes only the query/key/value
projections of the first audio-visual fusion block ($\sim$1.1\% of parameters,
with no added~module).

\noindent Our contributions: \textbf{(1)} recasting AV-TTA as \emph{granular
reliability modeling}, with \UGL{} generalizing per-sample scalar
reweighting through objective routing, \textbf{(2)} a closed-loop granular
objective suite under a hyperparameter-free inverse-risk controller with a
trust-floor recovery rule and an $\mathcal{O}(1/\sqrt{T})$ stationarity bound
for SGD on the fixed surrogate, \textbf{(3)} module-free
adaptation confined to the fusion-attention projections, and \textbf{(4)} experiments
where \UGL{} leads or ties in $28$ of $32$ source-free attention-fusion
columns (Table~\ref{tab:ks_video}), including both averages, and improves
on the source by $72\%$ under \emph{dual-modality} corruption on Kinetics50-C.

\section{Related Work}
\label{sec:related_work}
\begin{figure*}[t]
  \centering
  \includegraphics[width=0.83\textwidth]{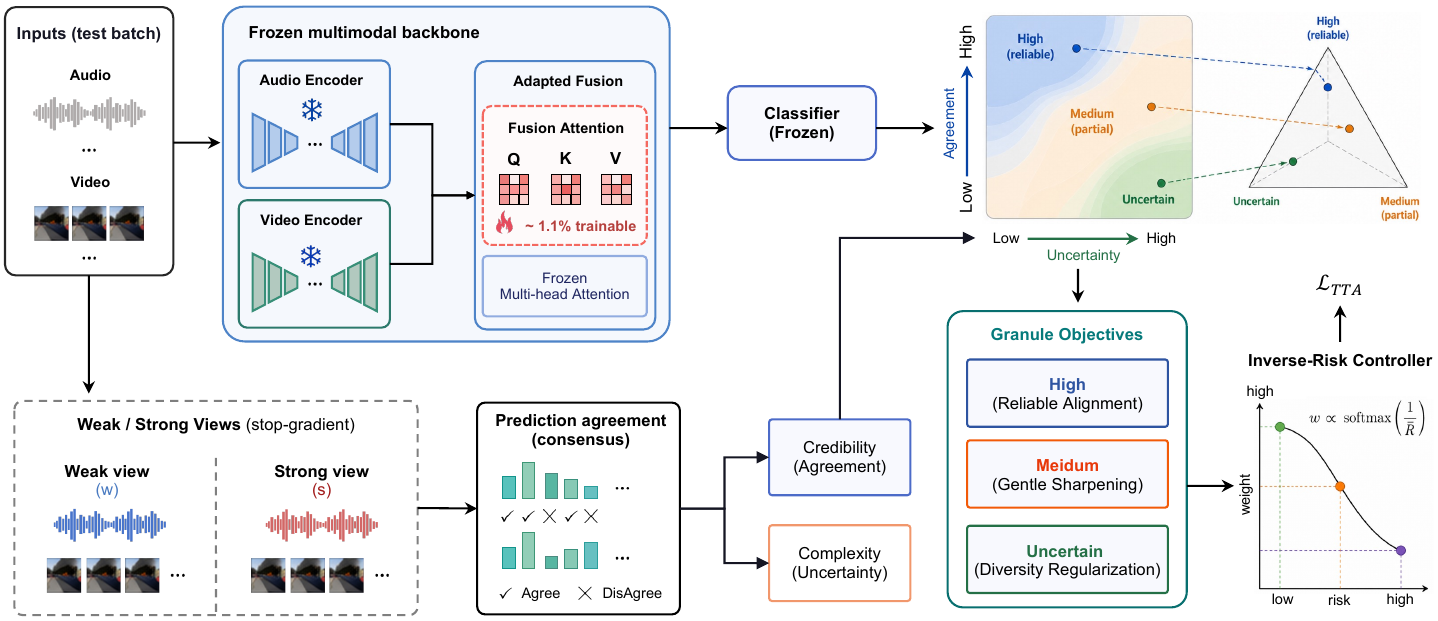}
  \caption{\UGL{} overview. The backbone fuses audio-visual
  tokens. Only the first fusion block's $\{q,k,v\}$ projections are adapted
  ($\approx$1.1\% of parameters). A stop-gradient weak/strong branch yields
  consensus credibility/complexity, which softly partition each sample into
  high/medium/uncertain granules (2-D partition and simplex insets), each driving
  its own objective. The hyperparameter-free inverse-risk controller
  ($w\propto\mathrm{softmax}(1/\bar{\mathcal{R}})$) fuses the granule risks into
  $\mathcal{L}_{\mathrm{TTA}}$, and one gradient step updates $\tilde\Theta$ only; for
  visual clarity the trust-floor guard (Eq.~\ref{eq:tfr}) is not drawn.}
  \label{fig:overview}
\end{figure*}
\noindent\textbf{Test-time and multi-modal adaptation.}
TTA adapts a model to an unlabeled target stream online. Optimization-based methods
minimize prediction entropy over normalization
parameters~\cite{wang2021tent}, with reliability filtering~\cite{DBLP:conf/icml/NiuW0CZZT22},
sharpness-aware updates~\cite{DBLP:conf/iclr/Niu00WCZT23}, disentangled sample
selection~\cite{lee2024deyo}, or forward-only adaptation~\cite{niu2024foa}.
Multi-modal TTA must additionally bridge an \emph{asynchronous reliability gap}:
READ~\cite{DBLP:conf/iclr/Yang0Z0024} reweights fusion by modality uncertainty and
ABPEM~\cite{zhao2025attention} bootstraps the corrupted modality from the clean
one. PTA~\cite{wang2026partition} partitions examples by prediction bias, while SuMi~\cite{guo2025smoothing} combines sample identification with information sharing across modalities.
MDAA~\cite{zhang2025mdaa} updates a closed-form classifier, TSA~\cite{chen2025tsa} gates adaptation by modality, and BriMPR~\cite{li2025bridging} tunes prompts using source statistics.
Other methods adjust class priors~\cite{zhou2025bayesian} or filter label noise~\cite{cao2025noisy,zanella2025realistic}.
In \UGL{}, predictions on two views of a target sample determine how it contributes to each loss (Fig.~\ref{fig:overview}).

\noindent\textbf{Uncertainty, granularity, and efficiency.}
Evidential Deep Learning~\cite{sensoy2018evidential} reads outputs as Dirichlet
evidence with a global uncertainty mass under Subjective
Logic~\cite{DBLP:books/sp/Josang16,DBLP:journals/pami/HanZFZ23}, while granular
computing represents information as soft fuzzy granules~\cite{sadeghi2025fuzzy};
\UGL{} uses view agreement and entropy to assign memberships. It then uses evidential alignment to encourage consistency on reliable examples~\cite{wang2024fuzzy}. For stability, recovery schemes such as
CoTTA~\cite{wang2022continual} and loss-spike resets~\cite{DBLP:conf/iclr/Niu00WCZT23}
restore weights to bound drift; \UGL's trust floor instead triggers on its own
high-trust granule mass (Section~\ref{sec:tfr}). Finally, parameter-efficient
fine-tuning~\cite{houlsby2019parameter,zaken2022bitfit,hu2021lora,dou2023loramoe}
confines updates to inserted modules; \UGL{} instead adapts an \emph{existing}
backbone slice---the first fusion block's $\{q,k,v\}$ projections---adding no
module and leaving the inference graph untouched.

\section{Preliminaries}
\subsection{Restricted-Subset Test-Time Updates}
Restricting test-time updates to a small parameter subset---added modules
(adapters~\cite{houlsby2019parameter}, low-rank factors~\cite{hu2021lora,
dettmers2023qlora}) or a sensitive backbone
slice~\cite{wang2021tent}---lowers optimizer memory, anchors the pre-trained
solution, and mitigates forgetting. \UGL{} selects the reliability-critical
slice, the fusion-attention projections (Section~\ref{sec:fapt}): no modules
added; the inference graph is unchanged.

\subsection{Notation and Problem Formulation}
\label{sec:notation}
We study reliability bias in multi-modal test-time adaptation under distribution
shift and modality corruption. Let
\begin{equation}
  F_{\Theta_s}=\{f_{\Theta^a_s},\,f_{\Theta^v_s},\,f_{\Theta^m_s},\,C_{\Theta_s}\}
\end{equation}
denote a pre-trained audio-visual model, where $f_{\Theta^a_s}$ and
$f_{\Theta^v_s}$ are uni-modal encoders, $f_{\Theta^m_s}$ a fusion module,
$C_{\Theta_s}$ a classifier, and $\Theta_s$ collects all source-trained
parameters. The model is trained on labeled data
$\mathcal{D}_{\mathrm{train}}=\{(x_i^a,x_i^v,y_i)\}_{i=1}^{\Ntr}\sim P(s)$ with
$\Ntr$ training pairs. At deployment it observes an unlabeled target stream
$\mathcal{D}_{\mathrm{test}}=\{(x_j^a,x_j^v)\}_{j=1}^{\Nte}\sim P(x)\neq P(s)$
of $\Nte$ pairs, where the shift may be covariate or semantic and corruption can
be modality-specific. For a target sample $j$,
\begin{equation}
\begin{gathered}
  z_j^a=f_{\Theta^a}(x_j^a),\qquad z_j^v=f_{\Theta^v}(x_j^v),\\
  p_\Theta(y\mid x_j)=\mathrm{softmax}\!\big(C_{\Theta}(f_{\Theta^m}(z_j^a,z_j^v))\big),
\end{gathered}
\end{equation}
where $\Theta$ are the current parameters, initialized at $\Theta_s$. TTA updates
a restricted subset $\tilde{\Theta}\subseteq\Theta$ (here, the fusion-attention
projections of Section~\ref{sec:fapt}) using only target data:
\begin{equation}
  \min_{\tilde{\Theta}}\;\mathbb{E}_{x\sim P(x)}\,
  \mathcal{L}_{\mathrm{tta}}\!\big(p_\Theta(\cdot\mid x)\big)
  \;\text{s.t.}\; \Theta\setminus\tilde{\Theta}\ \text{frozen}.
\end{equation}
Here $\Ntr$ and $\Nte$ count training and test pairs, respectively. We use $K$ for the number of classes and $B$ for the test batch size.
\begin{definition}[Reliability bias]
\label{def:bias}
Let $u_j^a,u_j^v\in[0,1]$ be per-modality uncertainty proxies and let
$w_j^a,w_j^v\ge0$, $w_j^a+w_j^v=1$, be the reliability weights the model
\emph{effectively} applies during fusion. Reliability bias is the mismatch between
the true per-modality reliability $r_j^m\propto 1-u_j^{m\star}$ (with $u^{m\star}$
the oracle corruption level) and the model's internal belief $w_j^m$, a gap that
yields persistent over- or under-weighting of one modality over the other.
\end{definition}

A reliability-aware MM-TTA objective therefore takes the form
\begin{equation}
\label{eq:reliability_obj}
  \min_{\tilde{\Theta}}\quad\mathop{\mathbb{E}}\limits_{\mathclap{x\sim P(x)}}\Bigl[
  w_j^{a}\mathcal{L}_{\mathrm{tta}}^{(a)}(x_j^{a})+
  w_j^{v}\mathcal{L}_{\mathrm{tta}}^{(v)}(x_j^{v})+
  \mathcal{L}_{\mathrm{tta}}^{(m)}(x_j^{a},x_j^{v})\Bigr],
\end{equation}
where $\mathcal{L}^{(m)}$ enforces reliability-aware cross-modal consistency.
Equation~\eqref{eq:reliability_obj} describes the role of modality reliability in fusion.
In practice, a fused prediction can be uncertain even when one input is clean.
\UGL{} estimates the reliability of the fused prediction from two views of the sample. The resulting memberships determine the adaptation loss, while the updated attention projections determine how much each modality contributes to the next prediction.
\section{Method}
\label{sec:method}
Figure~\ref{fig:overview} follows a test batch through \UGL{}.
A differentiable forward pass supplies the predictions to update. Two additional views estimate reliability with gradients disabled.
We first describe which parameters can change, then how each example contributes to the update and when to stop adapting.
\subsection{Fusion-Attention Projection Tuning}
\label{sec:fapt}
\begin{figure}[t]
  \centering
  \includegraphics[width=\columnwidth]{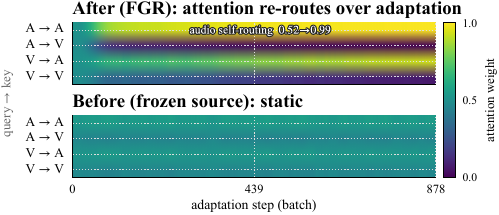}
  \caption{Fusion attention re-routes over the adaptation stream.
  Per-batch, head-averaged attention of the first fusion block (VGGSound-C
  traffic, $878$ steps), as per-query fractions routed to audio/video keys
  (rows). \emph{Top:} \UGL{} re-routes mass. A$\to$A climbs $0.52\!\to\!0.99$
  as trust accumulates. \emph{Bottom:} the frozen source is static. The colour gradient shows the
  live trajectory, not a fitted curve.}
  \label{fig:attn}
\end{figure}

Fusion attention determines which audio and video tokens each query uses. This gives us a direct way to adjust the relative influence of the two streams while preserving their individual encoders. We
confine all adaptation to the query/key/value projections of the \emph{first
audio-visual fusion block} of CAV-MAE~\cite{gong2023contrastive}, the earliest
point where the streams interact. The adaptable set is exactly
\begin{equation}
  \tilde{\Theta}=\{W_q,W_k,W_v,\mathbf{b}_q,\mathbf{b}_k,\mathbf{b}_v\},
\end{equation}
with $|\tilde{\Theta}|\approx 1.77\mathrm{M}$, i.e.\ $\approx\!1.1\%$ of the $166$M backbone; the classifier and all uni-modal
blocks stay frozen. This is deliberate on three counts: updating $\{W_q,W_k\}$
directly reshapes the attention map that reliability bias corrupts while $W_v$
re-weights the fused tokens; the frozen towers preserve modality-specific features;
and, unlike adapter/LoRA/prompt insertions, \emph{no module is added}---the
inference graph stays identical to the backbone. Adaptation's footprint is thus a
\emph{re-routing of the fusion-attention map} across the stream
(Fig.~\ref{fig:attn}): the tuned projections progressively concentrate attention
as trust accumulates while the frozen source stays static.

\subsection{Fuzzy Granular Soft Partitioning}
\label{sec:fuzzy}
\begin{figure}[t]
  \centering
  \includegraphics[width=\columnwidth]{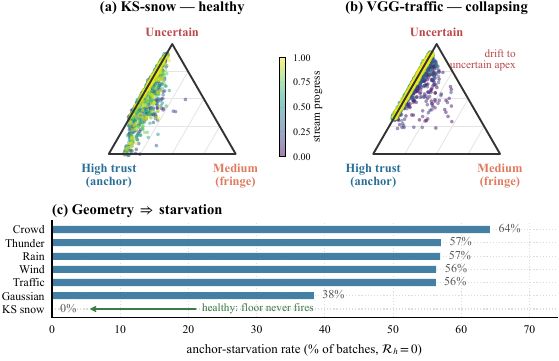}
  \caption{High-trust membership declines on collapsing streams.
  Each point represents one sample with coordinates $(\tilde\mu_h,\tilde\mu_m,\tilde\mu_u)$ and color indicating stream position.
  (a) On Kinetics50-C snow, samples remain near the high-trust corner.
  (b) On VGGSound-C traffic, late samples (yellow) move toward the uncertain vertex.
  (c) The fraction of batches with zero anchor risk ranges from $0\%$ on snow to $38$--$64\%$ on the collapsing streams.}
\label{fig:simplex}
\end{figure}
To replace brittle hard pseudo-labeling, we softly partition samples into three
uncertainty granules, \emph{high}, \emph{mid}, and \emph{uncertain}, using two
complementary, view-consensus signals. From the weak and strong probability
vectors $p^{(\mathrm{w})},p^{(\mathrm{s})}$ with mean $\bar p=\tfrac12(p^{(\mathrm{w})}+p^{(\mathrm{s})})$,
we define the cross-view \emph{credibility} (agreement) and the prediction
\emph{complexity} (normalized entropy):
\begin{gather}
\label{eq:cred}
  \mathrm{cred} = \exp\!\big(-\mathrm{JS}(p^{(\mathrm{w})}\,\|\,p^{(\mathrm{s})})\big)\in[0,1],\\
\label{eq:complexity}
  \mathrm{comp} = \frac{\mathcal{H}(\bar p)}{\log K}\in[0,1],
\end{gather}
($\mathrm{JS}$ is Jensen--Shannon divergence, $\mathcal{H}$ entropy). A sample is
reliable when the views \emph{agree} (high cred) \emph{and} the prediction is
decisive (low comp). With anchors $\theta_h,\theta_\ell$ and a single temperature
$\tau_g$, the graded memberships are
\begin{gather}
\label{eq:mem_high}
  \mu_{\mathrm{high}} = \sigma\!\Big(\tfrac{\mathrm{cred}-\theta_h}{\tau_g}\Big)\cdot
                          \Big(1-\sigma\!\Big(\tfrac{\mathrm{comp}-\theta_\ell}{\tau_g}\Big)\Big),\\
\label{eq:mem_unc}
  \mu_{\mathrm{unc}}  = \sigma\!\Big(\tfrac{\mathrm{comp}-\theta_\ell}{\tau_g}\Big),\\
\label{eq:mem_mid}
  \mu_{\mathrm{mid}}  = \big[\,1-\mu_{\mathrm{high}}-\mu_{\mathrm{unc}}\,\big]_{+},
\end{gather}
Here $\sigma$ denotes the logistic sigmoid and $[x]_+=\max(x,0)$. The high-trust membership is at most $1-\mu_{\mathrm{unc}}$, so the three memberships sum to one.
We detach them from the computation graph and denote the resulting weights by $\tilde\mu_{g,j}$ for granule $g\in\{h,m,u\}$ and example $j$.
A low-entropy prediction can still disagree across views. In that case the medium granule receives the mass withheld from the high-trust granule.
Away from the thresholds the partition becomes hard and three-way as $\tau_g$ tends to zero.
We use $\theta_h{=}0.9$, $\theta_\ell{=}0.5$, and $\tau_g{=}0.05$ for every corruption.
\subsection{Granule-Specific Objectives}
\label{sec:objectives}
Each membership weights a different loss. We divide each weighted sum by the total membership of its granule so that a large group does not dominate merely by its size.

\noindent\textbf{High trust.} We align Dirichlet evidence with the consensus pseudo-target.
For each class $k$, we sample $\log\alpha_k=\mu_k+\sigma_k\epsilon_k$, with independent standard normal $\epsilon_k$, and set $S=\sum_k\alpha_k$.
The alignment term $\mathcal A$ averages $\mathbb E[\log S-\log\alpha_k]$ over the target class distribution.
A detached triplet focal factor emphasizes the pseudo-label and the two hardest negative classes.
The KL term $\mathcal L_{\mathrm{KL}}$ regularizes the Gaussian over log evidence toward a standard normal prior.

\noindent\textbf{Medium trust.} We minimize $\mathcal L_{\mathrm{mid}}=\mathcal H(\mathbb E[p_j])$ to sharpen an ambiguous prediction without assigning a hard pseudo-label.

\noindent\textbf{Uncertain predictions.} For samples with high predictive entropy, we encourage diversity through $\mathcal L_{\mathrm{unc}}=-\mathcal H(\bar p_B)$, where $\bar p_B=B^{-1}\sum_j\mathbb E[p_j]$.
A batch in which every prediction concentrates on the same class incurs a larger loss than one spread across classes.
This distinction matters because an individual prediction can be sharp even when the batch has collapsed to a single class.
\subsection{Hyperparameter-Free Trust Controller}
\label{sec:trust}
\begin{figure}[t]
  \centering
  \includegraphics[width=\columnwidth]{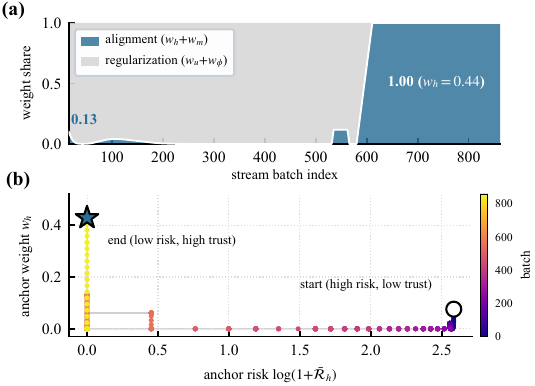}
  \caption{The balance shifts toward the two confidence-based losses on VGGSound-C thunder. (a) Over 878 batches, the combined weight $w_h+w_m$ (blue) rises from $0.13$ to $1.00$, with $w_h$ alone reaching $0.44$. Gray denotes the remaining weight on diversity and physics consistency. (b) The trajectory relates the running anchor risk to its weight.}
\label{fig:traj_vis}
\end{figure}
The gate scores each example independently of its position in the batch. The controller tracks how well the model satisfies each objective over successive batches.
Let $\mathcal R_h,\mathcal R_m,\mathcal R_u$ denote the three granule risks.
We also track a physics-consistency risk $\mathcal R_p$ that combines an energy residual with KL divergence between predictions on physically perturbed views and the moving-average teacher, with $\lambda_{\mathrm{phys}}=0.2$.
For $\mathcal R=(\mathcal R_h,\mathcal R_m,\mathcal R_u,\mathcal R_p)$ we maintain an exponential moving average (EMA),
\begin{equation}
\label{eq:ema}
  \bar{\mathcal{R}}_t = \rho\,\bar{\mathcal{R}}_{t-1} + (1-\rho)\,\mathcal{R}_t,
\end{equation}
with $\rho=0.9$. For $G=\{h,m,u,p\}$ the controller assigns
\begin{equation}
\label{eq:invrisk}
 w_g=\frac{\exp(1/(\bar{\mathcal R}_g+\epsilon))}
 {\sum_{k\in G}\exp(1/(\bar{\mathcal R}_k+\epsilon))},\quad g\in G.
\end{equation}
Here $\epsilon$ stabilizes the reciprocal. Lower running risk yields a larger weight. The controller requires no fitted mixing coefficient or softmax temperature.
These weights are shared across the batch, while each example retains its own memberships.
Figure~\ref{fig:traj_vis} shows how the relative weights evolve under thunder noise.

\noindent\textbf{Trust-floor recovery.}\label{sec:tfr}
The controller can keep assigning weight to an objective even after the examples that support it disappear.
When no sample passes the teacher-confidence gate, we set the high-trust risk to zero (Fig.~\ref{fig:simplex}).
Repeated loss of this anchor leaves the model vulnerable to drift as it sharpens its own predictions. Let
$s_t=\mathbf{1}[\mathcal{R}_h(t)=0]$ be the per-batch starvation indicator. The following rule checks for at least $\tau_f$ such events in the last $W$ batches.
\begin{equation}
\label{eq:tfr}
\begin{gathered}
  \textstyle\sum_{i=t-W+1}^{t} s_i \;\ge\; \tau_f
  \;\Longrightarrow\;
  \tilde\Theta \leftarrow \tilde\Theta_0,\\
  \text{teacher} \leftarrow \text{teacher}_0,\;\ \text{freeze}.
\end{gathered}
\end{equation}
On a reset, we restore the initial projections and EMA teacher and freeze both for all remaining batches.
This snapshot requires no source examples or feature statistics.
We use $W{=}10$ and $\tau_f{=}5$ for every stream. Until the trigger fires, the update is identical to that of \UGL{} without recovery.

\noindent\textbf{Final objective.}
The four risks enter a single update,
\begin{equation}
\label{eq:final}
 \mathcal L_{\mathrm{TTA}}=\sum_{g\in G} w_g\mathcal R_g+w_o\mathcal L_{\mathrm{ori}},
\end{equation}
where $\mathcal R_h$ includes both $\mathcal A$ and $\mathcal L_{\mathrm{KL}}$.
We set $w_o=4$ for the batch regularizer $\mathcal L_{\mathrm{ori}}$, which combines the balanced and risk-aware terms of READ~\cite{DBLP:conf/iclr/Yang0Z0024}.

\noindent\textbf{Relation to scalar weighting.}
With one active granule and no auxiliary terms, the routed loss reduces to a weighted mean of alignment losses.
With multiple granules, it can also distinguish batches that have identical per-example entropies but different class histograms.
For example, assigning two confident predictions to different classes increases the entropy of their mean even if each individual entropy stays fixed.
A fixed weighted sum of those individual entropies cannot capture this change.

\noindent\textbf{Optimization with fixed routing.}
Consider a fixed, lower-bounded surrogate $f$ with detached routing weights, an $L$-Lipschitz gradient, and unbiased stochastic gradients with variance at most $\zeta^2$.
For an SGD step of size $\eta\le 1/L$, smoothness gives
$\mathbb E[f_{t+1}]\le\mathbb E[f_t]-(\eta/2)\mathbb E\|\nabla f_t\|^2+L\eta^2\zeta^2/2$,
where $f_t=f(\tilde\Theta_t)$.
Summing over $T$ steps bounds the mean squared gradient by
$2(f_0-\inf f)/(\eta T)+L\eta\zeta^2$.
Taking $\eta$ proportional to $1/\sqrt T$ yields the standard $\mathcal O(1/\sqrt T)$ stationarity rate~\cite{ghadimi2013stochastic}.
This calculation concerns the fixed surrogate. The online algorithm recomputes memberships and risks as new batches arrive.

\subsection{Test-Time Adaptation Loop}
\label{sec:loop}
We form two views of each clip. For audio, we add Gaussian noise with standard deviations $0.02$ and $0.20$ for the weak and strong views, respectively.
The weak view masks two time intervals of length 10, and the strong view masks four of length 20. Both mask two frequency bands of width five.
For video, horizontal and vertical flips each have probability $0.25$ in the weak view and $0.50$ in the strong view.
We increase the rotation range from $\pm15^\circ$ to $\pm45^\circ$ and double the color jitter in the strong view.

We compute memberships without gradients, evaluate the risks on the main forward pass, and update only $\tilde\Theta$.
We then update the teacher by EMA. If the entropy-plus-physics risk increases, we restore the previous parameters and optimizer state and halve the learning rate.
The trust-floor check in Eq.~\eqref{eq:tfr} determines whether the next batch receives an update.
\section{Experiments}
\label{sec:exp}

\noindent\textbf{Benchmarks and protocol.} We evaluate on Kinetics50-C (KS50,
50 classes) and VGGSound-C (VGGSD, 309 classes), audio-visual benchmarks built
with the Hendrycks--Dietterich corruption protocol~\cite{hendrycks2019benchmarking}
and the exact 15 video / 6 audio corruptions of READ~\cite{DBLP:conf/iclr/Yang0Z0024}
and ABPEM~\cite{zhao2025attention}. Five of the six audio corruptions are
environmental sounds recorded in AudioSet (traffic, crowd, rain, thunder, and wind). Only the Gaussian audio noise is synthetic. Unless stated otherwise we corrupt a single modality at severity~5.

\noindent\textbf{Models and baselines.} The backbone is
CAV-MAE~\cite{gong2023contrastive} fine-tuned on the clean splits. We compare five
established TTA methods (Tent~\cite{wang2021tent},
MM-TTA~\cite{DBLP:conf/cvpr/ShinTZSLGKY22}, EATA~\cite{DBLP:conf/icml/NiuW0CZZT22},
SAR~\cite{DBLP:conf/iclr/Niu00WCZT23}, READ~\cite{DBLP:conf/iclr/Yang0Z0024}) and
ABPEM~\cite{zhao2025attention} under static-normalization late-fusion (LF) and
dynamic attention-fusion (AF) regimes, plus an oracle-informed TTTA$^\ast$~\cite{lei2024two} reference. \UGL{} runs one online Adam pass ($10^{-4}$, batch~64) adapting only the
first fusion block's $\{q,k,v\}$ projections ($\approx$1.1\% of parameters); all
gate anchors, loss weights, and trust-floor constants are fixed defaults shared
across every dataset and corruption, and the inverse-risk controller has no
tunable coefficient. We further compare three 2025--2026 methods under the identical protocol:
BriMPR~\cite{li2025bridging} via its official code (not source-free), and our
re-implementations of AVReCAP~\cite{maharana2026audiovisual} and
MG-MTTA~\cite{chen2026majorization} (single-target instantiation and
AV adaptation, respectively). Kinetics50-C contains 2,466 test clips and VGGSound-C contains 14,046. We compute top-1 accuracy for each corruption and average the resulting percentages with equal weight.
\subsection{Comparison with State of the Art}
\label{sec:sota}
\begin{figure*}[t]
  \centering
  \includegraphics[width=\textwidth]{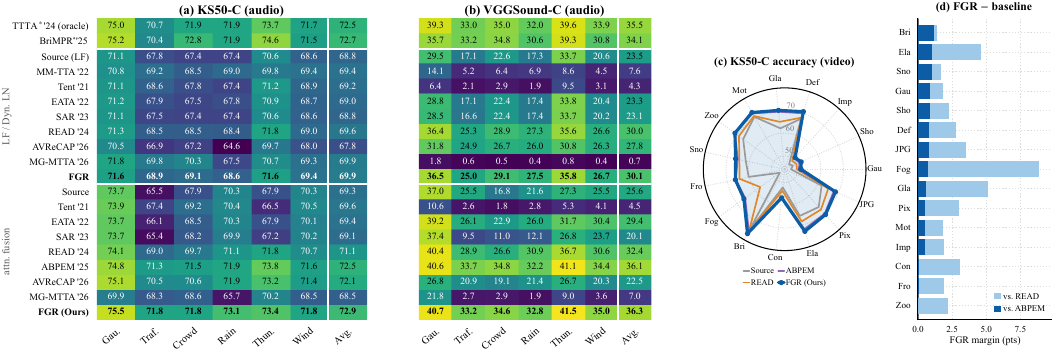}
  \caption{\UGL{} leads on both audio averages under attention fusion.
  (a,b) Top-1 accuracy (\%) for six audio corruptions at severity 5 on Kinetics50-C and VGGSound-C. White rules separate oracle, late-fusion, and attention-fusion settings. The symbol $^{\circ}$ follows Table~\ref{tab:ks_video}.
  (c) Kinetics50-C video accuracy under attention fusion.
  (d) Across all 15 video corruptions, \UGL{} gains $1.4$ to $8.9$ points over READ and $0.0$ to $1.2$ points over ABPEM, with a tie on zoom blur.}
\label{fig:audio_main}
\end{figure*}

\UGL{} achieves the highest average video accuracy among the source-free methods under attention fusion (Table~\ref{tab:ks_video}).
On Kinetics50-C video, it reaches $65.6\%$, compared with $65.0\%$ for ABPEM, $62.5\%$ for READ, and $59.9\%$ for the frozen model.
On VGGSound-C video, it reaches $58.3\%$.
Across all 15 video corruptions on each benchmark, \UGL{} improves on READ. On Kinetics50-C, the largest gain over READ occurs under fog ($66.3\%$ vs.\ $57.4\%$).
Figure~\ref{fig:audio_main} shows that \UGL{} also leads on average for audio corruption ($72.9\%$ and $36.3\%$), although ABPEM has a small advantage on Kinetics50-C thunder ($73.8\%$ vs.\ $73.4\%$).
\begin{figure}[t]
  \centering
  \includegraphics[width=\columnwidth]{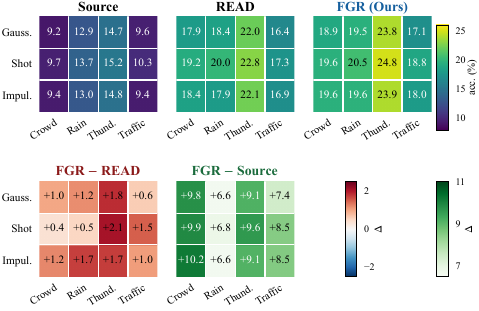}
  \caption{Dual-modality (compound) corruption on Kinetics50-C: $3$
  severe video noises $\times$ $4$ real recorded audio events, severity~5
  (batch~16). The un-adapted Source collapses and \UGL{} recovers most; the
  difference panels give FGR\,$-$\,READ (positive in all twelve cells) and
  FGR\,$-$\,Source ($+6.6$ to $+10.2$ points).}
  \label{fig:compound_vis}
\end{figure}
\begin{table*}[t]
\centering
\setlength{\tabcolsep}{1.0pt}
\renewcommand{\arraystretch}{0.78}
\scriptsize
\begin{tabular}{@{}l *{16}{c} !{\hspace{4pt}} *{16}{c}@{}}
\toprule
 & \multicolumn{16}{c}{Kinetics50-C (video)} & \multicolumn{16}{c}{VGGSound-C (video)} \\
\cmidrule(lr){2-17}\cmidrule(lr){18-33}
Method & Ga. & Sh. & Im. & De. & Gl. & Mo. & Zo. & Sn. & Fr. & Fo. & Br. & Co. & El. & Pi. & JP. & Avg. & Ga. & Sh. & Im. & De. & Gl. & Mo. & Zo. & Sn. & Fr. & Fo. & Br. & Co. & El. & Pi. & JP. & Avg. \\
\midrule
TTTA$^\ast$~'24 & 54.6 & 55.6 & 55.0 & 68.7 & 69.5 & 72.6 & 70.4 & 65.6 & 67.4 & 62.8 & 75.3 & 58.8 & 72.1 & 73.1 & 70.8 & 66.2 & 55.3 & 55.7 & 55.2 & 58.6 & 59.5 & 60.0 & 59.3 & 58.2 & 69.4 & 58.8 & 61.0 & 56.4 & 59.9 & 59.8 & 59.4 & 59.1 \\
BriMPR$^{\circ}$~'25 & 58.0 & 59.7 & 60.1 & 69.5 & 70.6 & 71.5 & 69.9 & 67.5 & 67.3 & 67.6 & 76.5 & 60.0 & 73.5 & 75.3 & 72.2 & 67.9 & 51.9 & 51.6 & 52.8 & 54.7 & 55.6 & 55.2 & 56.5 & 55.1 & 55.9 & 57.3 & 57.0 & 50.1 & 56.6 & 56.5 & 56.1 & 54.9 \\
\midrule
\multicolumn{33}{@{}l}{\emph{Late fusion / Dyn.\ LN regime}}\\*[0.5pt]\midrule
Source (LF) & 31.8 & 33.4 & 31.7 & 64.0 & 54.3 & 67.5 & 61.9 & 50.9 & 54.8 & 38.4 & 72.3 & 44.0 & 60.2 & 61.7 & 56.4 & 52.2 & 37.7 & 36.5 & 37.8 & 52.7 & 51.3 & 55.2 & 53.7 & 51.9 & 52.3 & 50.4 & 55.3 & 45.2 & 52.5 & 51.7 & 52.3 & 49.1 \\
MM-TTA~'22 & \textbf{46.2} & \textbf{46.6} & \textbf{46.1} & 58.8 & 55.7 & 62.6 & 58.7 & 52.6 & 54.4 & 48.5 & 69.1 & 49.3 & 57.6 & 56.4 & 54.6 & 54.5 & 7.1 & 7.3 & 7.3 & 44.8 & 41.5 & 48.0 & 45.5 & 27.4 & 23.5 & 30.5 & 46.9 & 24.2 & 40.3 & 40.7 & 45.7 & 32.0 \\
Tent~'21 & 28.6 & 29.8 & 28.3 & 63.4 & 51.1 & 67.7 & 61.7 & 46.5 & 51.3 & 24.5 & 72.3 & 38.6 & 60.7 & 61.8 & 54.9 & 49.4 & 7.6 & 6.8 & 7.2 & 53.1 & 52.1 & 55.5 & \textbf{54.5} & \textbf{52.6} & 32.7 & 16.0 & \textbf{55.9} & 16.6 & 52.6 & \textbf{54.2} & 53.1 & 38.0 \\
EATA~'22 & 31.8 & 33.3 & 31.6 & 64.2 & 54.6 & 67.7 & 62.2 & 51.3 & 54.7 & 38.1 & 72.5 & 44.2 & 60.4 & 62.0 & 57.0 & 52.4 & 37.7 & 36.5 & 37.7 & \textbf{53.2} & \textbf{52.3} & \textbf{56.0} & 54.4 & 52.4 & \textbf{52.9} & 51.0 & 55.0 & 45.2 & 53.5 & 52.3 & 52.7 & 49.5 \\
SAR~'23 & 31.9 & 33.3 & 31.7 & 63.8 & 54.0 & 67.7 & 61.8 & 50.7 & 54.5 & 38.8 & 72.3 & 44.0 & 60.3 & 62.0 & 56.5 & 52.2 & 37.7 & 36.4 & 37.7 & 52.8 & 51.5 & 55.5 & 53.9 & 51.9 & 52.5 & 50.4 & 55.4 & 44.8 & 52.7 & 51.8 & 52.3 & 49.2 \\
READ~'24 & 34.0 & 34.5 & 33.8 & \textbf{65.3} & 57.7 & 68.7 & 64.9 & 56.1 & 57.5 & 41.1 & \textbf{73.2} & 48.7 & 62.9 & 64.6 & 59.2 & 54.8 & 42.1 & 41.5 & 42.1 & 49.3 & 50.9 & 53.5 & 52.5 & 50.6 & 52.1 & 51.1 & 54.0 & 46.2 & 52.5 & 49.1 & 50.2 & 49.2 \\
AVReCAP~'26 & 43.1 & 44.3 & 44.5 & 62.9 & 59.0 & \textbf{69.4} & 65.5 & 57.4 & 58.1 & 54.4 & 72.2 & 49.4 & 64.1 & 65.0 & 62.6 & 58.1 & 41.0 & 40.3 & 41.1 & 44.5 & 46.1 & 47.1 & 46.4 & 46.3 & 47.1 & 44.9 & 48.7 & 43.4 & 47.4 & 45.2 & 46.1 & 45.0 \\
MG-MTTA~'26 & 16.3 & 11.5 & 9.1 & 49.6 & 24.3 & 54.1 & 30.8 & 14.6 & 16.8 & 5.9 & 60.5 & 6.7 & 22.3 & 24.2 & 20.0 & 24.4 & 2.7 & 0.9 & 0.4 & 1.7 & 1.2 & 1.9 & 1.9 & 0.8 & 0.7 & 0.6 & 3.2 & 0.5 & 1.4 & 0.9 & 1.6 & 1.4 \\
\textbf{FGR (Ours)} & 44.2 & 45.1 & 45.4 & 63.4 & \textbf{59.8} & 68.7 & \textbf{66.1} & \textbf{58.3} & \textbf{58.5} & \textbf{55.9} & 72.1 & \textbf{50.1} & \textbf{64.7} & \textbf{65.9} & \textbf{63.4} & \textbf{58.8} & \textbf{42.6} & \textbf{42.0} & \textbf{42.5} & 51.1 & 51.8 & 55.2 & 53.7 & 52.2 & 52.7 & \textbf{51.5} & 55.6 & \textbf{46.6} & \textbf{54.0} & 52.3 & \textbf{53.4} & \textbf{50.5} \\
\midrule
\multicolumn{33}{@{}l}{\emph{Attention-fusion regime}}\\*[0.5pt]\midrule
Source & 46.8 & 48.0 & 46.9 & 67.5 & 62.2 & 70.8 & 66.7 & 61.6 & 60.3 & 46.7 & 75.2 & 52.1 & 65.7 & 66.5 & 61.9 & 59.9 & 52.8 & 52.7 & 52.7 & 57.2 & 57.2 & 58.7 & 57.6 & 56.4 & 56.6 & 55.6 & 58.9 & 53.7 & 56.9 & 55.8 & 56.9 & 56.0 \\
Tent~'21 & 46.3 & 47.0 & 46.3 & 67.2 & 62.5 & 71.0 & 67.6 & 63.1 & 61.1 & 34.9 & 75.4 & 51.6 & 66.8 & 67.2 & 62.7 & 59.4 & 52.7 & 52.7 & 52.7 & 56.7 & 56.5 & 57.9 & 57.2 & 55.9 & 56.3 & 56.3 & 58.4 & 54.0 & 57.4 & 56.2 & 56.7 & 55.8 \\
EATA~'22 & 46.8 & 47.6 & 47.1 & 67.2 & 62.7 & 70.6 & 67.2 & 62.3 & 60.9 & 46.7 & 75.2 & 52.4 & 65.9 & 66.8 & 62.5 & 60.1 & 53.0 & 52.8 & 53.0 & 57.2 & 57.1 & 58.6 & 57.8 & 56.3 & 56.8 & 56.4 & 59.0 & 54.1 & 57.4 & 56.1 & 57.0 & 56.2 \\
SAR~'23 & 46.7 & 47.4 & 46.8 & 67.0 & 61.9 & 70.4 & 66.4 & 61.8 & 60.6 & 46.0 & 75.2 & 52.1 & 65.7 & 66.4 & 62.0 & 59.8 & 52.9 & 52.8 & 52.9 & 57.2 & 57.1 & 58.6 & 57.6 & 56.3 & 56.7 & 55.9 & 58.9 & 54.0 & 57.0 & 56.0 & 57.0 & 56.1 \\
READ~'24 & 49.4 & 49.7 & 49.0 & 68.0 & 65.1 & 71.2 & 69.0 & 64.5 & 64.4 & 57.4 & 75.5 & 53.6 & 68.3 & 68.0 & 65.1 & 62.5 & 53.6 & 53.6 & 53.5 & 57.9 & 57.7 & 59.4 & 58.8 & 57.2 & 57.8 & 55.0 & 59.9 & 55.2 & 58.6 & 57.1 & 57.9 & 56.9 \\
ABPEM~'25 & 50.3 & 51.1 & 50.4 & 70.0 & 69.6 & 72.5 & \textbf{71.2} & 65.2 & 66.2 & 65.6 & 75.7 & 56.6 & 71.9 & 70.5 & 67.8 & 65.0 & 54.0 & 53.9 & 54.0 & 58.2 & 58.1 & 59.6 & 59.3 & 57.5 & 58.2 & 58.2 & 60.2 & 56.2 & 59.1 & 57.5 & 58.3 & 57.5 \\
AVReCAP~'26 & \textbf{51.9} & \textbf{52.4} & \textbf{52.6} & 67.6 & 65.5 & 72.0 & 69.4 & 65.3 & 65.9 & 62.5 & 75.9 & 54.7 & 69.4 & 70.4 & \textbf{68.8} & 64.3 & 53.0 & 53.2 & 52.8 & 57.4 & 57.1 & 58.7 & 58.2 & 56.1 & 57.2 & 57.1 & 59.2 & 54.7 & 57.7 & 56.7 & 57.2 & 56.4 \\
MG-MTTA~'26 & 40.4 & 43.5 & 44.6 & 62.9 & 60.0 & 67.1 & 63.8 & 56.8 & 59.4 & 53.6 & 69.3 & 50.1 & 62.3 & 62.0 & 61.3 & 57.1 & 48.9 & 52.8 & 52.4 & 52.6 & 52.5 & 52.4 & 52.4 & 52.4 & 52.3 & 52.2 & 52.4 & 52.3 & 52.3 & 52.3 & 52.3 & 52.2 \\
\textbf{FGR (Ours)} & 51.2 & 52.0 & 50.9 & \textbf{70.8} & \textbf{70.2} & \textbf{73.0} & \textbf{71.2} & \textbf{66.2} & \textbf{66.3} & \textbf{66.3} & \textbf{76.9} & \textbf{56.7} & \textbf{72.9} & \textbf{71.0} & 68.6 & \textbf{65.6} & \textbf{54.9} & \textbf{55.1} & \textbf{55.0} & \textbf{59.7} & \textbf{59.2} & \textbf{60.2} & \textbf{60.2} & \textbf{58.3} & \textbf{58.5} & \textbf{59.0} & \textbf{60.8} & \textbf{56.9} & \textbf{59.9} & \textbf{58.4} & \textbf{59.0} & \textbf{58.3} \\
\bottomrule
\end{tabular}
\caption{Video corruption (severity~5, top-1 \%): Kinetics50-C (left
half) and VGGSound-C (right half), \emph{both} regimes (late-fusion/Dyn.\ LN
upper block; attention fusion lower). TTTA$^\ast$ is oracle-informed and
BriMPR$^{\circ}$ is \emph{not} source-free (it ships source statistics; our run
of its official code)---both sit outside the source-free comparison.
Bold marks the best source-free result per column and regime.}
\label{tab:ks_video}
\end{table*}

\subsection{Dual-Modality (Compound) Corruption: the Hardest Case}
\label{sec:compound}
When both modalities degrade, the model can no longer rely on an intact stream.
We pair three types of video noise (Gaussian, shot, and impulse) with four recorded sounds (crowd, rain, thunder, and traffic) on Kinetics50-C.
Both corruptions have severity~5 and the batch size is 16.
Across these twelve combinations, mean accuracy rises from $11.8\%$ for the source model to $19.1\%$ for READ and $20.3\%$ for \UGL{} (Fig.~\ref{fig:compound_vis}).
The $72\%$ relative gain over the source corresponds to $8.5$ percentage points.
The improvement over READ holds for every pair. For instance, combining shot noise with thunder yields $15.2\%$ accuracy for the frozen source, $22.8\%$ for READ, and $24.8\%$ for \UGL{}.
The two difference maps in Fig.~\ref{fig:compound_vis} show how much accuracy each pair recovers over the frozen model and how much further \UGL{} improves upon READ.

\subsection{Structural Ablation}
\label{sec:structural}
We keep the trainable projections fixed and vary how the loss is constructed.
\emph{Scalar} uses a single confidence-weighted alignment objective.
\emph{Hard gate} replaces graded memberships with threshold decisions, \emph{HE-off} substitutes cross-entropy for the evidential head, and \emph{Trust-off} uses uniform objective weights.
On a single 24\,GB GPU, the largest feasible batch for these variants was 32.
We therefore distinguish the main batch-64 reference from a matched batch-32 comparison.
\begin{table}[t]
\centering
\setlength{\tabcolsep}{2.6pt}
\renewcommand{\arraystretch}{0.86}
\scriptsize
\begin{tabular}{l c cccccc}
\toprule
 & KS50-C & \multicolumn{6}{c}{Kinetics50-C audio (per corruption)} \\
\cmidrule(lr){2-2}\cmidrule(lr){3-8}
Variant & video & Gau. & Traf. & Crowd & Rain & Thun. & Wind \\
\midrule
\textbf{Full \UGL{}} & \textbf{65.6} & \textbf{75.5} & \textbf{71.8} & \textbf{71.8} & \textbf{73.1} & \textbf{73.4} & \textbf{71.8} \\
\midrule
Hard gate & 64.6 & 73.2 & 70.7 & 70.6 & 71.7 & 71.7 & 70.6 \\
Trust-off & 63.7 & 72.2 & 69.4 & 68.5 & 71.8 & 70.5 & 71.3 \\
HE-off & 61.6 & 74.2 & 70.3 & 70.7 & 71.5 & 72.9 & 70.6 \\
\midrule
Scalar (no granules) & 64.4 & 74.8 & 69.7 & 70.1 & 71.0 & 71.5 & 70.8 \\
\bottomrule
\end{tabular}
\caption{Structural variants on Kinetics50-C. The video column averages 15 corruptions. The remaining columns report accuracy (\%) for each audio corruption. Full \UGL{} uses the batch-64 protocol of Table~\ref{tab:ks_video} and Fig.~\ref{fig:audio_main}. The variants use batches of 32.}
\label{tab:structural}
\end{table}

The differences in Table~\ref{tab:structural} reflect both the objective and the batch size.
For example, the video gap between full \UGL{} and Scalar is $1.2$ points across the two protocols.
At batch size 32, full \UGL{} averages $64.59\%$ on video and $72.02\%$ on audio over three seeds.
Under this matched protocol, routing improves on Scalar by $0.2$ points on video and $0.7$ on audio. The gains occur on 12 of 15 video corruptions and all six audio corruptions.

\noindent\textbf{Which predictions change?}
On Kinetics50-C snow, the frozen model correctly classifies $84.8\%$ of 505 high-trust examples and $59.2\%$ of 1,961 uncertain examples.
The groups differ in how much they benefit from adaptation.
\UGL{} corrects 124 mistakes and introduces 36 errors in the uncertain group.
In the high-trust group, it corrects five mistakes and introduces one error.
Thus most of the net improvement comes from the examples whose individual predictions are least reliable.

\subsection{Trust-Floor Recovery with Small Batches}
\label{sec:tfr_exp}
Smaller batches give the model more updates but fewer reliable examples per step.
On VGGSound-C audio at batch size 16, the trust floor triggers on all six corruptions and raises mean accuracy from $17.8\%$ to $\mathbf{22.6\%}$.
Without recovery, the anchor risk vanishes in $64.2\%$ of batches for crowd noise and $38.4\%$ for Gaussian noise. The floor triggers at batches 277 and 532, respectively.
On the traffic stream, resetting at batch 348 of 878 raises accuracy from $15.6\%$ to $19.5\%$.

Increasing the batch size from 16 to 32 to 64 reduces the fraction of traffic batches without anchors from $56\%$ to $12\%$ to zero.
At batch size 64, the floor remains inactive on all six audio streams, leaving the main results unchanged.

\subsection{Component Ablation and Efficiency}
\label{sec:component}
Table~\ref{tab:component} shows the cumulative gains on VGGSound-C defocus blur. Starting from robust augmentation ($57.8\%$), evidential alignment adds $1.2$ points, triplet focal risk adds $0.3$, and trust-controlled fusion adds $0.4$, bringing accuracy to $\mathbf{59.7\%}$.

\noindent\textbf{Efficiency.} Prediction retains the source model's forward pass. Adaptation adds auxiliary views and a backward pass.
On an RTX~4090 with Kinetics50-C Gaussian noise and batches of 16, \UGL{} and the frozen source took $1662$ and $1745$\,ms per batch with uncached inputs. Caching exposed the cost of adaptation ($1594$ vs.\ $93$\,ms).

\begin{table}[!t]
\centering
\setlength{\tabcolsep}{3.5pt}
\renewcommand{\arraystretch}{0.86}
\scriptsize
\begin{tabular}{l cccc c c}
\toprule
Configuration & RMA & HEO & TFR & TAL & Acc. & $\Delta$ \\
\midrule
Robust aug.\ (base) & \cmark & & & & 57.8 & --- \\
\quad + evidential & \cmark & \cmark & & & 59.0 & $+1.2$ \\
\quad + focal risk & \cmark & \cmark & \cmark & & 59.3 & $+0.3$ \\
\quad + trust fusion & \cmark & \cmark & \cmark & \cmark & \textbf{59.7} & $+0.4$ \\
\bottomrule
\end{tabular}
\caption{Cumulative component ablation on VGGSound-C Defocus (\%).
The $\Delta$ column gives the gain over the preceding row. The cumulative gain is $1.9$ percentage points.}
\label{tab:component}
\end{table}

\noindent\textbf{Sensitivity.} Three shuffles of Kinetics50-C snow yielded the same accuracy of $64.60\%$.
Varying the Monte Carlo budget over $\{1,5,10,20\}$ left accuracy unchanged to two decimal places on Gaussian noise ($52.38\%$) and brightness ($76.25\%$).
We use one draw at deployment.
On VGGSound-C snow, changing $w_o$ from 1 to 10 over the grid $\{1,2,4,6,8,10\}$ gave accuracies of $57.2$, $58.0$, $58.3$, $58.1$, $57.6$, and $57.7\%$, respectively. The default $w_o=4$ performs best in this sweep and stays fixed across datasets and corruptions.

\noindent\textbf{Limitations.} Gains are smaller under mild corruption, and five of the 50 classes regress on Kinetics50-C snow.
Consistently wrong predictions can agree across views and keep the high-trust granule populated.
The trust floor detects a shortage of anchors, so it cannot correct every harmful update or revise predictions made before a reset.

\section{Conclusion}
\label{sec:conclusion}
We proposed \UGL{}, a source-free method for audio-visual test-time adaptation. A prediction can be too uncertain to serve as a pseudo-label yet still reveal whether the model is collapsing onto a few classes.
\UGL{} uses reliable examples for evidential alignment, sharpens moderately confident predictions, and uses uncertain examples to maintain class diversity across the batch.
On Kinetics50-C with simulated snow, the uncertain group accounted for 88 of the 92 additional correct predictions after adaptation.
With updates confined to the first fusion block, \UGL{} outperformed READ on all 15 video corruptions of each benchmark and all twelve compound corruptions on Kinetics50-C.
Across the twelve pairs, mean accuracy rose from $11.8\%$ for the frozen model to $20.3\%$ for \UGL{}.
On VGGSound-C audio with small batches, restoring the source model after repeated anchor shortages raised mean accuracy from $17.8\%$ to $22.6\%$.
Together, these results show how reliability can guide both the choice of supervision and the decision to stop adapting.

\section*{Acknowledgments}
This work was supported by the National Natural Science Foundation of China (62436006, 62192731, 62192730) and the National Key R\&D Program of China (2023YFC3502900).
\bibliography{hyp}
\end{document}